\documentclass[runningheads]{llncs}
\usepackage[T1]{fontenc}
\usepackage[utf8]{inputenc}
\usepackage{graphicx}
\usepackage{microtype}
\usepackage{amsmath}
\usepackage{amssymb}
\usepackage{booktabs}
\usepackage{tabularx}
\usepackage{hyperref}
\usepackage{xcolor}
\hypersetup{colorlinks=true,linkcolor=black!70,citecolor=black!70,urlcolor=black!70,pdftitle={Finding Your Mastery Frontier: Prerequisite Graphs for Shorter Cold-Start Placement on Generated Course Ontologies}}
\graphicspath{{figures/}}
\begin{document}
\raggedbottom
\title{Finding Your Mastery Frontier: Prerequisite Graphs for Shorter Cold-Start Placement on Generated Course Ontologies}
\titlerunning{Finding Your Mastery Frontier}
\author{Cheng Arn David Goh\inst{1}}
\authorrunning{C.~A.~D.~Goh}
\institute{Department of Computer Science, University of Toronto\\\email{daveed@cs.toronto.edu}}
\maketitle

\begin{abstract}
Adaptive learning systems need to place learners at useful starting points without making them repeat material they already know or advancing them beyond unmet prerequisites. We study cold-start placement on generated prerequisite graphs, where the goal is to identify the set of skills currently available for study---the learner's mastery frontier---and estimate it without prior response history. Our uncertainty-minimization question selection (UMQS) method selects each question according to its expected effect on uncertainty over this entire set, allowing one answer to clarify several possible next skills. In paired simulations on three course graphs containing 25, 72, and 34 skills, UMQS reduced average questions by 35.3\%, 24.1\%, and 29.1\% relative to selecting among skills independently, with changes below 0.1 percentage point in prerequisite-valid release precision and frontier recall. The accompanying course-generation protocol uses a bounded evidence-driven navigator that maintains revisable structural hypotheses over source documents, chooses low-cost inspections, and supports map-reduce ontology generation for corpora beyond a single model context. Verification combines programmatic structural checks with human review. The results support UMQS as a promising operating point for efficient initial placement, though our diagnostic findings are synthetic and corpus-dependent. The prototype, source, and walkthrough are available at \url{https://quizvid.vercel.app}, \url{https://github.com/davidcagoh/adaptive-learner}, and \url{https://youtu.be/F2JhBMiRQqU}.
\end{abstract}

\section{Introduction}\label{sec:intro}
Adaptive instruction should let learners begin with material they are ready to learn and practice each concept after its foundations are in place~\cite{bloom1984twosigma}. To support this, a course needs three connected pieces: a set of assessable skills, a way to represent which concepts learners need to understand before others, and questions that provide evidence about those skills. The dependency structure matters because it determines what a learner is ready to study next. It must also remain reviewable: an incorrect dependency can send a learner to the wrong part of the course. These structures are straightforward to describe for a hand-authored course but harder to create and check when the source material consists of lecture notes, slides, or textbooks. A new learner adds a further problem: where should the system begin when it has no response history?

Response-history models estimate evolving mastery after learners begin practicing~\cite{corbett1995bkt,sparfatrace2013}. Prerequisite-aware systems use graph structure to sequence instructional items~\cite{csealkdd2019}, while recent generation systems construct course resources or curriculum graphs from source material~\cite{lohr2025learningobjects,gacek2025curriculum}. Cold-start placement connects these areas by using a reviewed course graph to decide where a new learner can begin.

Naive diagnostics face two opposing problems as courses grow. Testing skills one by one makes the number of questions grow with the number of assessable skills. A diagnostic that evaluates each skill in isolation can spend questions resolving uncertainties that do not change the learner's next available work. Releasing skills from sparse or guessed evidence creates the opposite failure: a learner may appear to know many downstream topics while an unmet prerequisite remains unverified. The result is both a long diagnostic and an unreliable placement decision.

We address these problems through adaptive placement assessment, treating placement as graph-structured set identification. Item responses estimate an initial course-level starting position. The later practice loop updates mastery during instruction and lies outside the diagnostic evaluation. In a prerequisite-structured course, the actionable output is the set of skills the learner is ready to study next. We call this set the learner's \emph{mastery frontier}: the skills whose prerequisites appear mastered and whose instruction can therefore begin.

In a cold-start diagnostic, questions should be selected for their expected effect on this entire set of next-available skills. Evidence about one prerequisite can affect several downstream skills, while evidence about a skill that is not yet reachable may have no immediate effect on placement. Our \emph{Uncertainty Minimization Question Selection} (UMQS) method chooses each question according to its expected reduction in uncertainty over the complete set of frontier-eligible skills. It uses the prerequisite graph to connect evidence about one skill to the downstream skills whose availability depends on it.

In paired simulations on three course graphs containing 25, 72, and 34 skills, UMQS reduced average questions by 35.3\%, 24.1\%, and 29.1\% relative to a baseline that selected among eligible skills independently. Prerequisite-valid release precision and frontier recall changed by less than 0.1 percentage point in the intended response regime. These results identify UMQS as a promising operating point for efficient initial placement. Real-learner and arbitrary-course performance remain untested.

The placement method depends on having a usable course structure and question bank. Our accompanying course-generation protocol takes selected lecture notes, slides, or textbook material and produces an ontology of assessable skills, prerequisite relations, and source-linked questions. It uses a bounded evidence-driven navigator to inspect long or structurally irregular documents, retains page-linked evidence, and applies programmatic checks before instructor review. This demonstration paper connects generated course structure to learner-facing placement while keeping semantic decisions with the instructor. We make three contributions:
\begin{enumerate}
\item an uncertainty-minimization question-selection method for cold-start placement on prerequisite graphs, evaluated against an independent-node baseline;
\item a source-linked ontology-generation protocol with bounded corpus navigation, structural checks, and an explicit instructor-review boundary; and
\item an integrated browser artifact connecting authoring, review, placement, and offline mastery practice.
\end{enumerate}
The remainder of the paper positions the method relative to adaptive placement, knowledge tracing, prerequisite-aware sequencing, and generated course structure. Section~\ref{sec:method} describes the course-generation pipeline, navigator, frontier representation, and selector. Section~\ref{sec:eval} reports the paired simulations and ontology audit. Section~\ref{sec:discussion} discusses the interpretation of these results, their limits, and deployment to new courses.

\section{System and Method}\label{sec:method}
\begin{figure}[t]\centering\includegraphics[width=\textwidth]{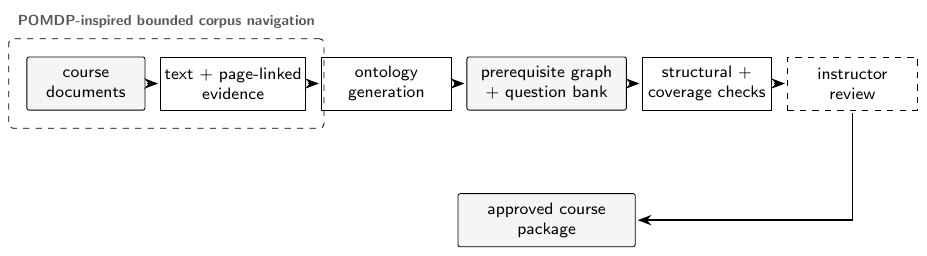}\caption{Course generation and instructor review. Source documents become page-linked evidence, an ontology with a prerequisite graph and question bank, and an approved course package for the learner-facing application.}\label{fig:pipeline}\end{figure}

Figure~\ref{fig:pipeline} summarizes course generation and review; Figure~\ref{fig:learner-loop} summarizes the learner-facing placement and practice loop.
\subsection{Corpus Navigation}\label{sec:navigator}
The authoring pipeline begins with a bounded collection of lecture notes, slides, or
textbook pages. It extracts text, tables of contents, headings, page locations, and
other document metadata. For long or structurally irregular documents, the navigator
then decides which evidence windows to inspect and how extracted text maps to source
pages. It can inspect the document type, a declared table of contents, tables-of-
contents pages in the body text, heading locations, candidate page offsets, and
embedded PDF bookmarks. Each inspection is recorded with its document and page
location.

Conceptually, navigation is a partially observable Markov decision process (POMDP).
The hidden state $S$ describes the document's structural organization and page
mapping. An action $a\in A$ inspects a bounded region or tests a structural route;
the resulting observation $o\in O$ contains headings, contents entries, offsets, or
bookmark evidence; and the action cost $c(a)$ represents extraction and model work.
The navigator can therefore be described by the conceptual tuple
$(S,A,O,T,Z,C)$, where $T$ describes how structural hypotheses evolve after an
inspection, $Z$ maps hidden structure and actions to observations, and $C$ assigns
inspection costs. Its objective is to gather enough evidence to select a supported
section-to-page route within a finite budget.

The navigator maintains two kinds of state. Observations are immutable records of
what an inspection found. Structural hypotheses are revisable interpretations of
those observations, such as the document's section layout or the offset between
textbook page numbers and PDF pages. Routes that assign source pages to sections
remain linked to the hypotheses that support them. When later evidence conflicts
with a hypothesis, the hypothesis can be revised while the earlier observation is
preserved.

The current implementation is a deterministic, bounded approximation to this
formulation. It uses a fixed action budget, keeps the action history replayable, and
stops when a structural route has enough support or when it reaches an explicit
fallback. The implementation uses no learned policy or full POMDP solver. When a route is
supported, it can divide a long corpus into document-level extraction tasks and
reduce the resulting candidates into one course ontology. When the evidence is
insufficient, the pipeline falls back to heading-bounded extraction. Embedded PDF
bookmarks are used only when they provide a usable deterministic route~\cite{lewis2020rag}. The efficiency of this corpus-routing step is evaluated in Section~\ref{sec:ontology-eval}.

\subsection{Course Package Generation and Human Review}\label{sec:ontology}
The extracted and navigator-approved evidence is passed to the course-generation
stages. The pipeline produces three linked artifacts: an ontology describing the
course skills and their prerequisite relationships, a question bank for assessing
those skills, and the source evidence supporting each generated item. Here, an
ontology is a structured course map whose nodes are assessable skills and whose
directed edges indicate which concepts learners need to understand before others.

Language-model stages propose and consolidate skill descriptions and infer
prerequisite edges supported by the source material. For assessment, the pipeline
first extracts usable questions already present in the source corpus and preserves
their source references. It generates additional questions only when the available
material does not provide sufficient coverage for an assessable skill. Each question
is linked to its intended skill and supporting evidence, so an author can inspect the
material behind a proposed course structure or assessment item.

Before final human review, programmatic checks test the package's structural and coverage
requirements. They verify the file formats, ensure that the prerequisite graph has
no cycles, check that skills can be ordered after their prerequisites, confirm that
generated claims point to source material, and measure representation of major source
sections.

This is followed by a human review stage in which the course instructor decides
whether each skill belongs in the course, verifies the prerequisite relationships,
and checks question clarity, answer correctness, skill alignment, and source support
before the package is used for learner placement. The skill identities belong to this
course package and do not transfer mastery across courses. A shared-concept layer
could assign canonical identifiers and instructor-reviewed equivalence, broader, or
narrower relations while local skills retain their source and assessment links.
Section~\ref{sec:ontology-eval} reports the edge
and question audits conducted for this study.
\subsection{Mastery Frontier and Baseline}\label{sec:frontier}
\begin{figure}[t]
\centering\includegraphics[width=0.72\textwidth]{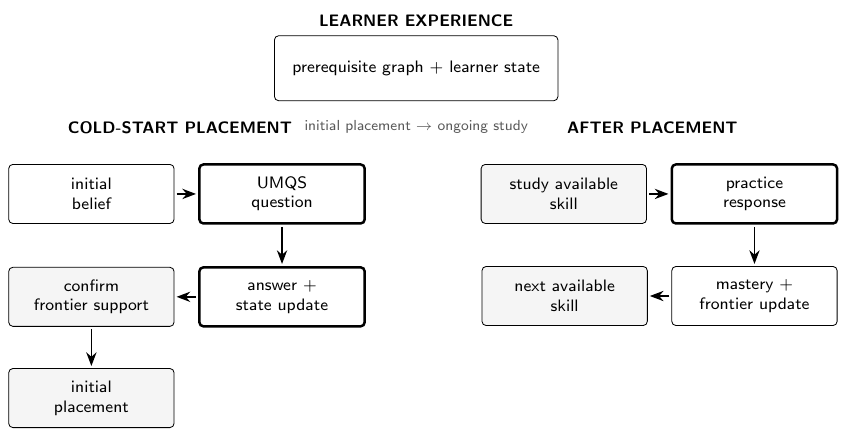}
\caption{Learner experience as two connected loops. Cold-start placement uses UMQS questions and response updates to produce an initial placement. After placement, the learner studies available skills, practice responses update the mastery state, and the frontier is recomputed for the next recommendation. Both loops use the prerequisite graph and learner state.}
\label{fig:learner-loop}
\end{figure}
Figure~\ref{fig:learner-loop} shows the learner-facing placement and practice loop.

Let $G=(V,E)$ be a prerequisite DAG, with one node in $V$ for each skill and an edge in $E$ from a prerequisite to the skill it supports. A learner state is a mastered set $M\subseteq V$. A node $i$ is \emph{frontier-eligible} when $i\notin M$ and every prerequisite of $i$ belongs to $M$:
\begin{equation}F(M)=\{i\in V\setminus M:\operatorname{pre}(i)\subseteq M\}.\label{eq:frontier-def}\end{equation}
Nodes outside $M\cup F(M)$ are not yet reachable. The diagnostic seeks enough evidence to identify $F(M)$ and avoid releasing a skill whose prerequisites remain unmastered. The baseline selects the currently eligible skill with the greatest individual uncertainty and applies the same prerequisite rules, question pool, response model, and placement-release rules as UMQS.

\subsection{Uncertainty Minimization Question Selection}\label{sec:selector}
The idealized UMQS objective maintains a belief over prerequisite-consistent learner states. Let $Z=(Z_i)_{i\in V}$ be the binary mastery state, let $D_t$ be the responses observed so far, and let $b_t(z)=P(Z=z\mid D_t)$ be the current belief. The prerequisite graph maps each state to a mastery frontier:
\begin{equation}F(z)=\{i\in V:z_i=0,\ z_j=1\text{ for every prerequisite }j\text{ of }i\}.\label{eq:frontier-belief}\end{equation}
For a candidate question $q$ and possible response $y$, the belief update is
\begin{equation}b_{t+1}(z)\propto P(Y_q=y\mid z)b_t(z),\label{eq:belief-update}\end{equation}
where the response likelihood may include question-specific slip and guess probabilities. UMQS selects the question with the largest expected information gain about the frontier:
\begin{equation}q_t^*=\arg\max_q\left[H(F(Z)\mid D_t)-\mathbb{E}_{Y_q}\,H(F(Z)\mid D_t,Y_q)\right].\label{eq:frontier-ig}\end{equation}
This conceptual objective values evidence that distinguishes possible sets of next-available skills.

The current implementation uses a Gaussian belief over one latent mastery dimension per skill as an approximation to this objective. In this approximation, $\mu$ is the current average mastery estimate, $\Sigma$ records uncertainty and relationships among estimates, $w$ identifies the skill tested, $y$ encodes the response, and $\sigma^2$ represents response noise. For question vector $w$ and response $y$, the single-skill update is
\begin{equation}K=\frac{\Sigma w}{w^\top\Sigma w+\sigma^2},\quad\mu'=\mu+K(y-w^\top\mu),\quad\Sigma'=\Sigma-Kw^\top\Sigma.\label{eq:kalman}\end{equation}
In the selected configuration, the prior gives every skill the same independent starting uncertainty. For each candidate question, we estimate its expected reduction in uncertainty over the probability that each skill is unmastered and ready to begin, and select the largest reduction. The selector values a question when its answer can change which next skills are available, including the effect on several downstream frontier candidates.

The selector comparison in Section~\ref{sec:selector-eval} isolates the effect of evaluating the frontier as a set from the independent-node baseline.

\section{Evaluation}\label{sec:eval}
Because no learner response dataset with known mastery is available, we use paired simulations on three evaluation graphs: Introduction to Mathematical Finance (MAT1856) and Introduction to Machine Learning (CSC2515) at the University of Toronto, and Computer Architecture (CG3207) at the National University of Singapore, containing 25, 72, and 34 skills. Learner states are prerequisite-consistent, and paired conditions share states and simulated answers. The intended regime has $p(\mathrm{correct}\mid\mathrm{mastered})=0.90$ and $p(\mathrm{correct}\mid\mathrm{unmastered})=0.25$. Each skill has at most four eligible questions. The navigation comparison measures pipeline efficiency and structural validity, the author audit records observed editing, and the selector comparison measures simulated placement burden and prerequisite-valid release under this response model.

We report average and median questions; the average captures total question cost and the median the typical burden. These counts describe simulated placement burden; psychometric item validity and mastery inference with real learners remain unevaluated. For each released skill, we check whether all true prerequisites were mastered. Prerequisite-valid release precision is the share passing this check, and frontier recall is the share of truly next-available skills released. We also report the fraction of learners receiving at least one release with an unmastered prerequisite.

\subsection{Efficiency Gain from Corpus Navigation}\label{sec:ontology-eval}
We evaluate the generation pipeline separately from placement. On one probabilistic machine-learning textbook, using the PDF's section outline to select pages reduced measured extraction-plus-edge model time from 619.5 to 431.4 seconds, a 30.4\% reduction relative to heading-bounded extraction. Both arms had zero schema failures. A single-author audit recorded the semantic edits: of 50 generated prerequisite edges, the author kept 23, revised 11, and rejected 16. Of 40 questions, 35 were retained unchanged and five were revised for missing context or source dependence.

\subsection{Controlled Selector Comparison}\label{sec:selector-eval}
The selector comparison compares independent-node selection with UMQS. UMQS reduces average questions by 35.3\%, 24.1\%, and 29.1\% on MAT1856, CSC2515, and CG3207, respectively, while prerequisite-valid release precision and frontier recall change by less than 0.1 percentage point. Table~\ref{tab:selector} reports the course-wise averages and medians.
\begin{table}[!ht]\centering\scriptsize\caption{Independent-node and UMQS selection in the intended response regime. Cells report average / median questions; each course has 1,200 paired learners.}\label{tab:selector}\begin{tabular}{@{}lrr@{\quad}rr@{}}\toprule &\multicolumn{2}{c}{Independent, skill by skill}&\multicolumn{2}{c}{UMQS}\\ Course&Mean&Median&Mean&Median\\\midrule MAT1856&37.05&34&23.98&20\\ CSC2515&113.20&109&85.96&80\\ CG3207&50.49&49&35.78&32\\\bottomrule\end{tabular}\end{table}

\section{Integrated Artifact}\label{sec:artifact}
The public prototype connects the generated ontology, question bank, browser diagnostic, and mastery loop. For an instructor or teaching assistant, a successful interaction produces source-linked skills, prerequisite edges, and questions that can be inspected and revised before approval. For a learner, it produces a mastery frontier and a next-available skill after the placement questions. For a course author, it reports estimated input tokens, generation strategy, and cost before returning a package for review. These criteria concern inspectable system outputs; usability and placement accuracy with real users remain unevaluated.

Gallery courses require no author API key, learner state remains on the learner's device, and the diagnostic runs in the browser. Custom generation requires a provider key, sends it to the generation endpoint for the request, and discards it afterward. Obtaining a key and paying model costs remain adoption barriers. The demonstration at \url{https://quizvid.vercel.app} includes the three evaluation courses---MAT1856, CSC2515, and CG3207---and exposes the skill tree and frontier move. Source and a walkthrough are available at \url{https://github.com/davidcagoh/adaptive-learner} and \url{https://youtu.be/F2JhBMiRQqU}.
\section{Related Work}\label{sec:related}
Our work connects learner-state estimation, prerequisite-aware learning paths, adaptive assessment, and automated construction of course resources. Table~\ref{tab:capabilities} compares representative systems using capabilities documented in their primary reports. ``NR'' means that the cited report does not describe the capability.

\begin{table}[t]
\centering\scriptsize
\caption{Capabilities reported by representative related systems. Construction covers course input, graph and question generation, prerequisite validation, and human approval. Learner use covers cold-start placement, historical-data requirements, mastery updating, and interfaces. NR means not reported.}
\label{tab:capabilities}
\renewcommand{\arraystretch}{1.06}
\begin{tabularx}{\textwidth}{@{}l>{\raggedright\arraybackslash}X>{\raggedright\arraybackslash}X>{\raggedright\arraybackslash}X@{}}
\toprule
Work & Course construction and approval & Placement and learner use & Validation \\
\midrule
BKT~\cite{corbett1995bkt} & Course construction and approval NR & History-based mastery updates; cold-start placement and learner interface NR & Learner responses \\
CSEAL~\cite{csealkdd2019} & Uses learner/item structure; generation and approval NR & History-based adaptive paths; cold-start placement and interface NR & Real datasets \\
Annabi--Nguyen~\cite{prereqdiscovery2023} & Learns a prerequisite graph from learner histories; questions and approval NR & History-based recommendation; cold-start placement and interface NR & Simulated students \\
Lohr et al.~\cite{lohr2025learningobjects} & Course material to generated questions and semantic annotations; human validation required & Placement, mastery loop, and learner interface NR & Artifact ratings \\
Gacek--Adrian~\cite{gacek2025curriculum} & Syllabi to a Wikidata-linked curriculum graph; questions and approval NR & Placement, mastery loop, and learner interface NR & Curriculum case study \\
This work & Course documents to a skill graph and extracted or generated questions; structural checks and instructor approval & Cold-start frontier placement without learner history; browser mastery loop and interface & Paired simulation and author audit \\
\bottomrule
\end{tabularx}
\end{table}

\paragraph{Learner-state estimation and cold-start methods.}
Bayesian Knowledge Tracing and SPARFA-Trace estimate evolving knowledge from response histories and optimize learner-state estimation or response prediction after data accumulate~\cite{corbett1995bkt,sparfatrace2013}. Cold-start knowledge-tracing methods use learned initialization, transfer, or concept representations: MAML-KT uses few-shot initialization, csKT uses kernel bias and cone attention, and TechCD transfers concept-graph embeddings~\cite{maml_kt_2026,cskt2025,techcd2023}. Our task uses direct responses to identify an initial frontier from a reviewed prerequisite graph; it does not compare predictive performance with these learned models.

\paragraph{Prerequisite structures and adaptive sequencing.}
Knowledge Space Theory represents feasible combinations of mastered concepts and transitions between knowledge states~\cite{falmagne1990intro}; Chahine and Grinshpon use it to identify calculus learning paths~\cite{kstcalculus2020}. Matsui represents learner and teacher knowledge structures as graphs, while CSEAL and recent target-oriented work use prerequisite structure for adaptive learning-path recommendation~\cite{matsui1997knowledge,csealkdd2019,teks2026}.

These systems use prerequisites for sequencing and recommendation. UMQS uses the graph to define the complete set of currently supported skills and values a question when its answer can change several possible next skills.

\paragraph{Adaptive assessment.}
Computerized adaptive testing provides methods for item calibration, selection, and stopping under uncertainty~\cite{vanderlinden2010cat}. Our diagnostic applies adaptive selection to a course graph and stops when it has enough evidence to determine currently available skills; the controlled comparison tests this frontier-level objective against independent skill-by-skill selection. Item calibration remains outside the present evaluation.

\paragraph{Automated course and prerequisite construction.}
Annabi and Nguyen learn prerequisite structure within a knowledge-tracing model and evaluate it through simulated recommendation~\cite{prereqdiscovery2023}. Lohr et al. generate course-specific annotated learning objects with retrieval augmentation and report stronger structural and semantic than relational annotations, with continued human validation required~\cite{lohr2025learningobjects}. Gacek and Adrian extract concepts and prerequisites from syllabi, link them to Wikidata, and construct a curriculum graph~\cite{gacek2025curriculum}.

Our bounded evidence-driven navigator produces a source-linked artifact from supplied documents. Programmatic checks verify structure and coverage, and an instructor reviews meanings, prerequisite directions, and question quality before placement. The contribution connects this reviewed structure to cold-start frontier identification through uncertainty minimization.

\section{Discussion}\label{sec:discussion}
Across three course graphs, UMQS reduced average simulated questions by 24.1--35.3\% relative to independent selection, with changes below 0.1 percentage point in prerequisite-valid release precision and frontier recall. The result supports accounting for shared prerequisite structure during question selection; its magnitude varies with the course structure and question bank.

On one probabilistic-machine-learning textbook corpus, section-guided navigation reduced extraction-plus-edge model time by 30.4\% with no schema failures. The audit revised or rejected a substantial portion of proposed prerequisite edges and retained most sampled questions. Automated processing organizes candidates and checks; the instructor remains responsible for the package's meaning and pedagogical quality.

Learner states and responses were simulated, so the question counts do not establish real learner burden, fatigue, disengagement, or response dependence. The experiments used prerequisite-consistent states, one response model and stopping policy, and at most four eligible questions per skill; results may change with noisy learners, incomplete banks, alternative mastery definitions, or weak or ambiguous graphs. One author conducted the ontology review, so expert agreement, semantic correctness, psychometric item validity, and learning gains remain unestablished. The representation is subject-agnostic in design, but controlled evaluation covered only three courses.

Deployment requires instructor review of skills, prerequisite directions, source evidence, and questions. Skills remain local to each course; cross-course use would require a shared concept layer with reviewed mappings to local evidence. Image-only documents require preprocessing, and custom authoring requires provider-key setup and model costs; the curated gallery avoids those requirements. Real learners, psychometric item review, and independent reviewers are needed to test placement accuracy, question burden, adoption, and downstream learning. Within these boundaries, the results identify prerequisite-aware uncertainty minimization as a promising connection between generated course structure and efficient initial placement.
\bibliographystyle{splncs04}
\bibliography{refs}
\end{document}